\documentclass{article}

\usepackage{microtype}
\usepackage{graphicx}
\usepackage{subcaption}
\usepackage{booktabs}

\usepackage{hyperref}
\usepackage{xurl}

\usepackage[accepted]{icml2026}
\makeatletter
\renewcommand{\Notice@String}{Preprint.}
\makeatother

\usepackage{bm}
\usepackage{amsmath}
\usepackage{amsthm}
\usepackage{amssymb}
\usepackage{algorithm}

\usepackage{algpseudocode}
\usepackage{xcolor}
\usepackage{array}
\usepackage{natbib}
\usepackage{tabularx}
\usepackage{fontawesome5}

\icmltitlerunning{DARL: Decision-Aligned Reinforcement Learning}
\begin{document}

\twocolumn[
  \icmltitle{Decision-Aligned Reinforcement Learning \texorpdfstring{\\}{} for Time-Series Foundation Models}

  \icmlsetsymbol{equal}{*}
  \icmlsetsymbol{intern}{\textdagger}
  \icmlsetsymbol{correspondence}{\faEnvelope[regular]}

  \begin{icmlauthorlist}
    \icmlauthor{Yifan Bao}{NUS,intern,equal} 
    \icmlauthor{Jun Hao Liew}{SFRA,equal}
    \icmlauthor{Yihao Ang}{NUS}
    \icmlauthor{Anthony K. H. Tung}{NUS}
    \icmlauthor{Xu Liu}{SFRA}
    \icmlauthor{Taha Aksu}{SFRA} 
    \texorpdfstring{\\}{}
    \icmlauthor{Hanshu Yan}{SFRA,correspondence}
    \icmlauthor{Doyen Sahoo}{SFRA}
    \icmlauthor{Silvio Savarese}{SFRA}
    \icmlauthor{Junnan Li}{SFRA,correspondence}
  \end{icmlauthorlist}

  \icmlaffiliation{NUS}{National University of Singapore}
  \icmlaffiliation{SFRA}{Salesforce AI Research}

  \icmlcorrespondingauthor{Hanshu Yan}{hanshu.yan@salesforce.com}
  \icmlcorrespondingauthor{Junnan Li}{junnan.li@salesforce.com}

  \icmlkeywords{Time Series Foundation Models, Decision-Aligned Reinforcement Learning, DARL, Quantile-Guided Exploration}
  
  \vskip 0.15in
  \begin{minipage}{\textwidth}
\centering
\captionsetup{hypcap=false}
\includegraphics[width=\linewidth]{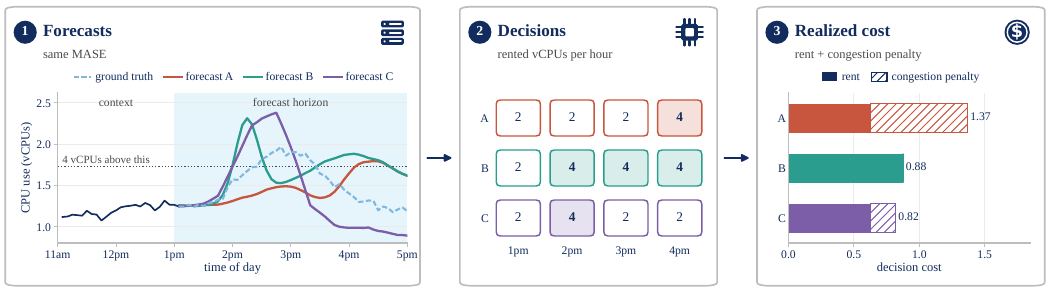}
\captionof{figure}{Equal forecast accuracy can yield different decision costs. Left: three CPU-usage forecasts have the same mean absolute scaled error (MASE). Middle: each forecast selects hourly capacity rentals. Right: rent and realized congestion yield different total costs, reflecting discrete capacity choices and asymmetric penalties.}
\label{fig:motivation}
\end{minipage}

  \vskip 0.15in
]

\printAffiliationsAndNotice{\icmlEqualContribution \textsuperscript{\textdagger}Work done during an internship at Salesforce.}

\begin{abstract}
Operational systems use time-series foundation models (TSFMs) to plan staffing, compute, and energy, yet forecasts with similar accuracy can induce decisions with very different costs.
We introduce DARL (Decision-Aligned Reinforcement Learning), which post-trains quantile-output TSFMs directly on the costs of the decisions their forecasts induce, querying the existing decision system as a black box.
To turn quantile outputs into a trainable sampling policy, we propose quantile-guided exploration (QGE): the trainable model sets where to sample, while a frozen pretrained copy sets how widely to explore on each side, yielding complete forecast paths with differentiable log densities.
Across call-center staffing, cloud allocation, and generator commitment with Moirai~2.0 and Chronos-2, DARL outperforms predictive fine-tuning in all six settings, reducing decision cost by 25.8\% on average relative to the pretrained model, compared with 7.0\% for fine-tuning. Our code is publicly available at https://github.com/SalesforceAIResearch/DARL.
\end{abstract}

\section{Introduction}
\label{sec:intro}

Time-series foundation models (TSFMs), including Moirai~2.0 \citep{liu2025moirai2}, Chronos-2 \citep{ansari2025chronos2}, and TimesFM \citep{das2024decoder}, forecast new series without task-specific training, which makes them attractive building blocks for operational planning. In practice, a forecast is rarely the end product. A decision system turns it into staffing levels, cloud rentals, or generator schedules, and the operator pays for the cost of those commitments rather than for forecast error. The two objectives can disagree sharply \citep{donti2017task,mandi2024decision}. In cloud allocation, capacity is purchased in discrete units, so forecasts with identical accuracy can select different instances and incur different costs (Figure~\ref{fig:motivation}): an underestimate that crosses a capacity threshold triggers congestion penalties, whereas an overestimate pays for idle resources. Pretraining and standard fine-tuning optimize predictive losses and leave this gap unaddressed.

Decision-focused learning trains predictors for downstream decision quality, but it typically obtains training signals by differentiating through optimization structure \citep{elmachtoub2022smart,amos2017optnet} or by fitting a differentiable surrogate of the cost \citep{shah2022decision}. The closest TSFM work adapts Moirai for downstream decisions through a learned cost surrogate \citep{beichter2025decision}. Deployed decision systems often break these assumptions. They combine integer choices, service constraints, search procedures, and external solvers that expose neither gradients nor a convenient structure, and a surrogate introduces approximation error between the training signal and the true cost. What these systems do provide is the ability to \emph{evaluate} a candidate forecast: run the rule and score the resulting commitment against the realized outcome.

Our key insight is that a decision system does not need to be differentiable to teach a forecaster; it only needs to score alternatives. We introduce DARL (Decision-Aligned Reinforcement Learning), which treats a forecast as an action and the negative decision cost as its reward (Figure~\ref{fig:darl-pipeline}). For each historical instance, DARL samples candidate forecast paths, passes each through the existing decision rule, evaluates the resulting commitments against the realized future, and updates the forecaster with a group-relative policy gradient \citep{williams1992simple,shao2024deepseekmath,ahmadian2024back}. The decision system is queried as a black box, so DARL needs no solver gradients, no learned surrogate, and no change to the rule or its cost model. At deployment, the adapted model supplies the median forecast as before, so DARL fits into existing pipelines without additional inference cost.

Applying policy gradients to TSFMs raises a modeling challenge. Quantile-output models predict values at a few marginal quantiles and leave the density between quantiles, its tails, and dependence across forecast coordinates unspecified, so they do not define the sampling policy that RL requires. We propose \emph{quantile-guided exploration} (QGE), which separates where to explore from how widely to explore. The trainable model sets the forecast around which candidates are sampled, and a frozen pretrained copy sets the lower and upper exploration scales from its quantile gaps. A continuous two-piece normal kernel converts these asymmetric scales into complete forecast paths with an explicit score. The forecast can therefore move toward lower decision cost while exploration keeps the input-dependent, asymmetric uncertainty learned in pretraining, unlike the unit-variance Gaussian scoring used in prior forecasting RL \citep{qi2025tpo}.

We evaluate DARL on call-center staffing, cloud resource allocation, and generator commitment with Moirai~2.0 and Chronos-2 (Table~\ref{tab:main-results}). DARL with QGE outperforms both the pretrained model and supervised fine-tuning (SFT) in all six task--backbone settings. It reduces decision cost by 25.8\% on average relative to the pretrained model, compared with 7.0\% for SFT, which itself improves on the pretrained model in every setting. The gains show up in operational outcomes: DARL roughly halves the share of staffing intervals that miss their service target and lowers cloud overload rates from 2.2\% to at most 0.7\%. Changing the reward's cost weights also lets operators steer the labor--service trade-off without modifying the decision system.

In summary, our contributions are:
\begin{itemize}
  \setlength{\itemsep}{2pt}
  \item \textbf{A decision-cost RL framework for TSFMs.} We formulate TSFM adaptation as policy optimization against the costs of an existing decision system. The framework requires only cost queries, with no decision-system gradients, no learned surrogate, and no change at deployment.
  \item \textbf{Reference-guided sampling for decision learning.} We propose QGE, which turns quantile-output TSFMs, both single-pass and autoregressive, into path-level sampling policies with differentiable log densities by combining a trainable sampling location with exploration scales from a frozen pretrained reference.
  \item \textbf{Evaluation of operational value.} Across three operational tasks and two TSFMs, we show that DARL consistently outperforms predictive fine-tuning on decision cost, trace the gains to concrete operational outcomes, and show that reward weights steer the resulting trade-off.
\end{itemize}

\section{Problem Setting}
\label{sec:problem}

We adapt a forecasting model to reduce the cost of resource commitments made before future demand is known. The downstream decision rule and cost model are fixed within each adaptation configuration (Table~\ref{tab:scenario-overview}).

\begin{table*}[t]
\centering
\small
\renewcommand{\arraystretch}{1.12}
\setlength{\tabcolsep}{4pt}
\setlength{\aboverulesep}{0.6ex}
\setlength{\belowrulesep}{0.7ex}
\caption{Three operational scenarios share a forecast--decision--cost interface. Full decision rules and costs are in Appendix~\ref{app:tasks}.}
\label{tab:scenario-overview}
\begin{tabularx}{\textwidth}{@{}>{\raggedright\arraybackslash}p{2.1cm}>{\raggedright\arraybackslash}p{2.7cm}>{\raggedright\arraybackslash}p{4.1cm}>{\raggedright\arraybackslash}X@{}}
\toprule[0.9pt]
\textbf{Task} & \textbf{Forecast} & \textbf{Decision} & \textbf{Cost} \\
\midrule[0.45pt]
Call-center staffing & Incoming calls per interval & Agents to schedule & Under-/overstaffing and service-level penalties \\
\addlinespace[3pt]
Cloud allocation & CPU and memory usage & Hourly instance type and its capacity & Instance rent and congestion penalties \\
\addlinespace[3pt]
Generator commitment & Electricity demand & Generator on/off schedule and advance grid purchases & Running/start-up and purchase costs, minus surplus resale revenue \\
\bottomrule[0.9pt]
\end{tabularx}
\end{table*}

\subsection{Problem formulation}
\label{sec:decision-interface}

The decision system consumes one forecast trajectory, using the median forecast by default. Given history $\bm x$, a quantile-output TSFM produces values $\bm q_{\theta,\tau}(\bm x)$ at selected indices $\tau$, learned through quantile regression \citep{liu2025moirai2,ansari2025chronos2}. Let $\tau_D$ denote the deployment index, with default $\tau_D=0.5$, and let $\bm f_\theta(\bm x)$ be the forecast supplied to the decision rule. For a single-pass model, $\bm f_\theta=\bm q_{\theta,\tau_D}$; an autoregressive model rolls out the selected outputs on its own preceding forecasts. This convention selects a trajectory from the model outputs rather than passing a predictive distribution to the decision system.

A fixed decision rule converts a forecast into an operational commitment. Let $s$ contain information available at planning, such as capacity, service requirements, and initial conditions, and let $\bm y$ be the realized target path over $H$ steps. The rule produces $a=D(\hat{\bm y},s)$ from a candidate forecast $\hat{\bm y}$; the cost model evaluates $C(a,\bm y;s)$. Additional realized inputs, such as staffing handle times, are implicit in the cost notation and unavailable at planning. Resource constraints, service thresholds, and commitments coupled across time make this cost distinct from forecast error.

Our goal is to adapt the pretrained model to minimize decision cost directly, keeping $D$ and $C$ fixed within each training configuration. With $\ell(\hat{\bm y};s,\bm y)=C(D(\hat{\bm y},s),\bm y;s)$, the objective over historical instances is $\min_\theta J(\theta)$, where
\begin{equation}\label{eq:deployment-objective}
J(\theta)=\mathbb E_{\bm x,s,\bm y}
[\ell(\bm f_\theta(\bm x);s,\bm y)].
\end{equation}
Training requires only query access to the costs of alternative forecasts on each historical instance: for every candidate, we run $D$ and evaluate $C$ against the same realized outcome. The query-only interface accommodates discrete choices, search procedures, and external solvers without their derivatives or a particular optimization structure, which is what allows DARL to work with decision systems already in operation. Appendix~\ref{app:notation} collects the notation, and Section~\ref{sec:method} develops the learning procedure.

\subsection{Operational scenarios}
\label{sec:use-cases}

We instantiate this interface in three operational scenarios (Table~\ref{tab:scenario-overview}). They are chosen to cover distinct decision structures: per-interval integer search, hourly catalog selection, and horizon-level scheduling with coupled commitments. Appendix~\ref{app:tasks} gives the full rules, costs, fixed inputs, and solver details; experimental data and splits appear in Table~\ref{tab:tasks}.

\paragraph{Call-center staffing.}
\label{sec:case-staffing}
Forecast call counts determine integer staffing for each 15-minute interval through an Erlang-C search with service and occupancy constraints \citep{gans2003telephone,aksin2007modern}. Planning uses training-period mean handle times. Realized calls and handle times determine hindsight staffing and the attained service level. Cost charges understaffed agent-hours, overstaffed hours when service meets its target, and breach and severity penalties otherwise.

\paragraph{Cloud resource allocation.}
\label{sec:case-cloud}
Forecast CPU and memory usage at 5-minute resolution determine one catalog instance for each hour. The rule minimizes rent plus forecast congestion cost, committing all hourly rentals at the forecast origin. Evaluation charges the selected instance's rent and realized CPU and memory congestion, using an M/M/1 response-time penalty above a utilization target \citep{harchol2013performance}.

\paragraph{Generator commitment.}
\label{sec:case-generator}
Forecast hourly electricity demand determines a binary generator schedule and advance grid purchases over the whole horizon. Dynamic programming accounts for generation, running and start-up costs and minimum run times \citep{carrion2006computationally}. Once demand is realized, dispatch adapts within the committed schedule; remaining shortage is purchased at the balancing price and surplus is resold \citep{morales2014integrating}. Cost includes these purchases and operating charges minus resale revenue. Balancing supply is unlimited, so all demand is served.

\section{Decision-Aligned Reinforcement Learning}
\label{sec:method}

\begin{figure*}[t]
\centering
\includegraphics[width=\linewidth]{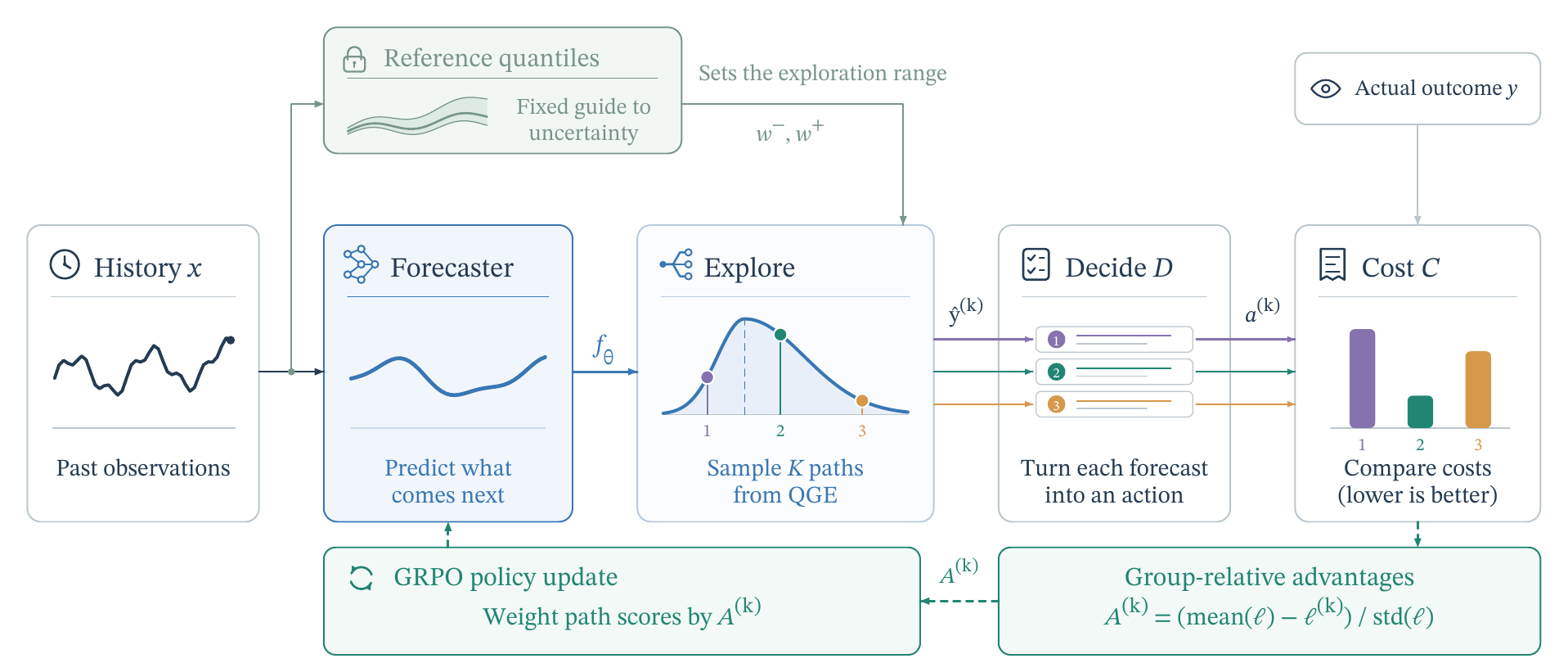}
\caption{DARL learns from decision costs through QGE and GRPO. The trainable model determines the forecast $f_\theta$; a frozen pretrained copy sets lower and upper exploration scales. Each of $K$ sampled paths induces a decision and cost, linked by matching colors. GRPO standardizes negative costs within the group and updates $\theta$ while $\theta_0$, $D$, and $C$ remain fixed, using one on-policy update per rollout and zero KL weight. Equal-cost groups receive zero advantages. Operational information $s$ is omitted; exploration is shown for one coordinate.}
\label{fig:darl-pipeline}
\end{figure*}

DARL adapts the forecaster directly on downstream decision costs (Figure~\ref{fig:darl-pipeline}). For each historical instance, we sample $K$ forecast paths, apply the fixed rule $D$ to each, and evaluate the resulting decisions with $C$ against the realized outcome. Group Relative Policy Optimization (GRPO) turns these costs into a forecaster update (Section~\ref{sec:framework}), and quantile-guided exploration (QGE) supplies the samples and log densities that this update requires (Section~\ref{sec:policy}).

\subsection{Learning from decision costs}
\label{sec:framework}
\label{sec:estimator}

Given a sampling strategy $\mathcal S$ with forecast-path policy $\pi_{\theta,\mathcal S}(\cdot\mid\bm x)$, define the expected decision cost:
\begin{equation}\label{eq:objective}
J_{\mathcal S}(\theta)=\mathbb E_{\bm x,s,\bm y}\!
\left[\mathbb E_{\hat{\bm y}\sim\pi_\theta(\cdot\mid\bm x)}
\ell(\hat{\bm y};s,\bm y)\right].
\end{equation}
Here $\pi_\theta$ suppresses the sampler index. This stochastic objective averages over sampled paths, while the deployment objective $J$ in \eqref{eq:deployment-objective} evaluates the deterministic forecast.

We optimize this objective with GRPO \citep{shao2024deepseekmath}, which needs no learned value function, using one on-policy update per rollout and zero KL weight.
For each instance, we draw $K$ paths $\hat{\bm y}^{(k)}$
and evaluate their costs $\ell^{(k)}$. We standardize the rewards within the group:
\begin{equation}\label{eq:grpo-advantage}
A^{(k)}=\frac{\bar\ell-\ell^{(k)}}{\sigma_\ell},
\end{equation}
where $\bar\ell$ and $\sigma_\ell$ are the mean and standard deviation
of the $K$ costs for that instance. If all candidates incur the same
cost, we set their advantages to zero.

With sampled paths and advantages held fixed, the one-step GRPO surrogate has ascent direction
\begin{equation}\label{eq:estimator}
\widehat g_{\mathrm{GRPO}}
=\frac1K\sum_{k=1}^K A^{(k)}
\nabla_\theta\log\pi_\theta(\hat{\bm y}^{(k)}\mid\bm x).
\end{equation}
The update raises the likelihood of forecasts whose decisions cost less than the group average. Standardization makes it invariant to each instance's cost scale; as in GRPO for language models, this trades exact unbiasedness with respect to $-\nabla_\theta J_{\mathcal S}$ for lower variance.

\subsection{Quantile-guided exploration (QGE)}
\label{sec:policy}
\label{sec:randomization}

QGE supplies the tractable sampling policy that \eqref{eq:estimator} requires by separating where to explore from how widely. At each conditioning input, it samples around the trainable forecast $\bm f_\theta(\bm x)$, while lower and upper quantile gaps from a frozen pretrained copy set how widely to explore on either side. These widths stay fixed at that input as decision-cost learning moves the forecast, so the policy gradient acts only on the forecast location, which is exactly the output used at deployment. A continuous two-piece normal kernel gives the sampling density and its location score.

The reference quantile gaps carry input-dependent scale and asymmetry learned in pretraining. Let $q_{\theta_0,\tau,t}$ denote the frozen reference
output at quantile level $\tau$ and forecast coordinate $t$, For each coordinate $t$, define
\begin{equation}\label{eq:widths}
\begin{aligned}
w^-_t(\bm x)&=\max\left\{
\frac{q_{\theta_0,0.5,t}-q_{\theta_0,0.1,t}}{z_{0.9}},
\epsilon_t\right\},\\
w^+_t(\bm x)&=\max\left\{
\frac{q_{\theta_0,0.9,t}-q_{\theta_0,0.5,t}}{z_{0.9}},
\epsilon_t\right\}.
\end{aligned}
\end{equation}
where $z_{0.9}=\Phi^{-1}(0.9)\approx1.28$, where $\Phi$ is the standard normal cumulative distribution function. Dividing by $z_{0.9}$ converts the gaps to normal-based scales. The floor $\epsilon_t>0$ keeps both widths positive. Because all terms come from the reference or fixed constants, the widths have no trainable-parameter derivative at a fixed input.

A two-piece normal kernel turns these widths into samples
and a normalized density. A fixed \emph{exploration multiplier} $\kappa>0$ scales both widths. Let $f_{\theta,t}(\bm x)$ denote coordinate $t$ of the forecast vector $\bm f_\theta(\bm x)$.
Independently at each coordinate, draw $z_t\sim\mathcal N(0,1)$
and a signed width $\xi_t$, then sample
\begin{equation}\label{eq:sampling}
\hat y_t=f_{\theta,t}(\bm x)+\kappa\,\xi_t|z_t|,
\quad
\xi_t=\begin{cases}
-w^-_t & \text{w.p. }\frac{w^-_t}{w^-_t+w^+_t},\\[2pt]
\phantom{-}w^+_t & \text{otherwise.}
\end{cases}
\end{equation}
The side probabilities assign more mass to the wider side and make the density continuous at the join, where both one-sided derivatives vanish (Appendix~\ref{app:kernel}). Independent coordinate draws define a product density at this input. The density has its mode at $\bm f_\theta$, and its mean and
median generally differ from $\bm f_\theta$ when the two
widths are unequal. The reference quantile gaps determine how widely QGE samples.

Autoregressive QGE factors the path policy into conditional block densities. At block $b$, both models receive $\bm x_b=(\bm x,\hat{\bm y}_{<b})$, which augments the observed history with earlier sampled blocks. The same kernel is applied at that input, and multiplying its conditional densities gives the path likelihood (Appendix~\ref{app:autoregressive}). Widths remain fixed with respect to $\theta$ at each sampled history, although adaptation changes the distribution of histories visited. Within-block noise is independent; dependence between blocks arises through their sampled histories.

The score has a closed form through the forecast location. Write $w_t(\hat y_t;\bm x)$ for $w^-_t(\bm x)$ when $\hat y_t<f_{\theta,t}(\bm x)$, and $w^+_t(\bm x)$ otherwise. For one block at fixed input $\bm x$, the \emph{score function}, or parameter gradient of the log density, is
\begin{equation}\label{eq:score}
\nabla_\theta\log\pi_\theta(\hat{\bm y}\mid\bm x)
=\sum_t\frac{\hat y_t-f_{\theta,t}(\bm x)}{\kappa^2w_t(\hat y_t;\bm x)^2}
\nabla_\theta f_{\theta,t}(\bm x),
\end{equation}
with sampled paths and conditioning histories held fixed. We evaluate that density before task-specific clipping or rounding inside $D$; autoregressive path scores sum the conditional block scores (Appendix~\ref{app:autoregressive}).

\subsection{Training and checkpoint selection}
\label{sec:training}
\label{sec:deployment}

Training alternates path sampling, decision-cost evaluation, and GRPO updates over minibatches $\mathcal B$ (Algorithm~\ref{alg:method}). We initialize $\theta$ from the pretrained parameters $\theta_0$ and keep the QGE reference frozen. Updates use decision-cost rewards alone, with no auxiliary pinball loss. Candidate sampling is used only during training; inference uses the median forecast defined in Section~\ref{sec:decision-interface}, so the adapted model is a drop-in replacement for the pretrained one.

\begin{algorithm}[t]
\caption{DARL post-training}
\label{alg:method}
\begin{algorithmic}[1]
\Require Pretrained $\theta_0$, sampler $\mathcal S$, fixed $D,C$,
         data $\{(\bm x_i,s_i,\bm y_i)\}$, group size $K$
\State Initialize $\theta\gets\theta_0$ and sampler-specific fixed quantities
\Repeat
  \State Sample a minibatch $\mathcal B$
  \For{$i\in\mathcal B$}
    \State Sample $K$ paths from $\pi_{\theta,\mathcal S}(\cdot\mid\bm x_i)$
    \State $\ell_i^{(k)}\gets C(D(\hat{\bm y}_i^{(k)},s_i),\bm y_i;s_i)$ for all $k$
    \State Compute within-group advantages $A_{ik}$ using \eqref{eq:grpo-advantage}
    \State Evaluate path log densities with sampled paths and histories held fixed
  \EndFor
  \State Take one GRPO step using the minibatch mean of the update directions in \eqref{eq:estimator}
\Until{the update budget is reached}
\State \Return checkpoint with lowest deterministic validation decision cost
\end{algorithmic}
\end{algorithm}

Checkpoint selection evaluates the forecast that the operational system will actually use. Whereas training uses group-relative advantages computed from sampled decision costs, we select the checkpoint with the lowest empirical validation cost of the deterministic median forecast under $J$ in \eqref{eq:deployment-objective}, and testing evaluates the same forecast.

\section{Experiments}
\label{sec:experiments}

Our experiments address three questions. (i) Does decision-cost adaptation improve the operational value of pretrained forecasters beyond predictive fine-tuning (Section~\ref{sec:main})? (ii) Which design choices matter, in particular the exploration scale and the sampling policy (Section~\ref{sec:ablations})? (iii) Can operators steer the learned behavior through the reward (Section~\ref{sec:pareto})?

\subsection{Experimental setup}
\label{sec:setup}

\begin{table*}[t]
\centering
\footnotesize
\setlength{\tabcolsep}{3pt}
\caption{Task data, forecast horizons, and chronological splits. Each task uses a 4{,}000-step context. Appendix~\ref{app:tasks} specifies filtering, decision rules, and normalized costs.}
\label{tab:tasks}
\begin{tabularx}{\textwidth}{@{}l>{\raggedright\arraybackslash}p{3.0cm}l>{\raggedright\arraybackslash}p{4.3cm}>{\raggedright\arraybackslash}X@{}}
\toprule
Task & Data & Step, $H$ & Split (train / val. / test) & Cost charged \\
\midrule
Call-center staffing & USBank, 6 queues & 15\,min; 96
  & Through 15 Jun 2003 / 16 Jun--27 Jul 2003 / 28 Jul--26 Oct 2003
  & Under- and overstaffed agent-hours, plus a penalty per interval missing the service level \\
Cloud allocation & Bitbrains, 1{,}750 VMs & 5\,min; 48
  & per VM: first 22.5 / next 2.5 / last 5 days
  & Instance rent at list price plus a latency penalty when realized utilization exceeds 80\% \\
Generator commitment & GIFT-Eval Electricity, 342 customers & 1\,h; 48
  & 2011--2013 / Jan--Jun 2014 / Jul--Dec 2014
  & Advance purchases, generation, running and start-up costs; shortage at $4\times$, surplus resold at $0.5\times$ \\
\bottomrule
\end{tabularx}
\end{table*}

\paragraph{Tasks and backbones.}
Staffing, cloud allocation, and generator commitment test decisions made by integer search, hourly catalog selection, and horizon-level planning. Table~\ref{tab:tasks} summarizes the data, chronological splits, and forecast horizons. Each episode uses a 4{,}000-step context to plan the next $H$ steps, then scores the commitment against the realized future. The tasks combine measured time series with specified decision rules and operational costs; Appendix~\ref{app:tasks} gives the data processing, fixed inputs, and cost equations. Moirai~2.0 \citep{liu2025moirai2} forecasts autoregressively with univariate inputs, while Chronos-2 \citep{ansari2025chronos2} supports single-pass multivariate forecasting.

\paragraph{Baselines and protocol.}
\emph{Base} deploys the pretrained model. \emph{SFT} fine-tunes it on the same training windows with its native pinball loss, the standard way to adapt a TSFM to new data. \emph{DARL (QGE)}, our full method, adapts it with decision-cost rewards and QGE sampling. To isolate the role of the sampling policy, we also evaluate \emph{DARL (PL)}, which replaces QGE with piecewise-linear quantile interpolation under the same group-relative update. All methods share the same task-specific decision rule and cost parameters, and all deploy the median forecast, so differences in cost reflect only the forecaster. We select checkpoints by median-forecast validation cost and freeze them for testing. QGE uses $\kappa=1$ and $K=16$ candidates per instance; PL also uses $K=16$. Appendix~\ref{app:training-configurations} elaborates the training settings of these methods.

\paragraph{Metrics.}
Lower decision cost is better. We average window costs within each queue, VM, or customer, then weight series equally to obtain $\widehat J_m$ for method $m$. Adapted-model entries show $100(\widehat J_m/\widehat J_{\mathrm{Base}}-1)$ relative to the same backbone's Base; the Base row gives absolute cost. Avg. equally weights the six relative changes. Differences between table entries are percentage-point margins on this Base-normalized scale.

\subsection{Decision cost and operational outcomes}
\label{sec:main}

DARL achieves the lowest decision cost in all six task--backbone settings, reducing cost by 25.8\% on average relative to Base, more than three times the 7.0\% reduction from SFT (Table~\ref{tab:main-results}). SFT is a strong baseline: it improves on Base in every setting, so DARL's gains go well beyond what better predictive fit alone provides. Gains are consistent across the autoregressive Moirai~2.0 and the single-pass Chronos-2.

\begin{table}[ht]
\centering
\small
\setlength{\tabcolsep}{2.5pt}
\caption{Test decision cost using median forecasts: absolute cost for Base and percentage change relative to the same backbone's Base for adapted models (lower is better; bold: lowest cost). Avg. equally weights the six relative changes.}
\label{tab:main-results}
\begin{tabular*}{0.9\columnwidth}{@{\extracolsep{\fill}}lrrr@{}}
\toprule
Backbone & Base & SFT & \textbf{DARL} \\
\midrule
\multicolumn{4}{@{}l}{\textit{Staffing}} \\
\quad Moirai~2.0 & 34.06 & $-7.4\%$ & $\mathbf{-26.2\%}$ \\
\quad Chronos-2 & 34.18 & $-6.6\%$ & $\mathbf{-26.6\%}$ \\
\addlinespace
\multicolumn{4}{@{}l}{\textit{Cloud}} \\
\quad Moirai~2.0 & 0.815 & $-8.8\%$ & $\mathbf{-44.7\%}$ \\
\quad Chronos-2 & 0.830 & $-18.6\%$ & $\mathbf{-50.7\%}$ \\
\addlinespace
\multicolumn{4}{@{}l}{\textit{Generator}} \\
\quad Moirai~2.0 & 0.675 & $-0.4\%$ & $\mathbf{-3.1\%}$ \\
\quad Chronos-2 & 0.675 & $-0.4\%$ & $\mathbf{-3.2\%}$ \\
\midrule
Avg. & -- & $-7.0\%$ & $\mathbf{-25.8\%}$ \\
\bottomrule
\end{tabular*}
\end{table}

\paragraph{Staffing: fewer missed service targets.}
DARL reduces staffing cost by 26.2\% on Moirai~2.0 and 26.6\% on
Chronos-2, compared with 7.4\% and 6.6\% for SFT, respectively. It roughly halves the
share of intervals missing the service target, from 30.6\% to
14.6\% on Moirai~2.0 and from 31.6\% to 15.5\% on Chronos-2, whereas SFT leaves this share almost unchanged. On both
backbones, DARL schedules have fewer understaffed and more
overstaffed agent-hours than Base (Table~\ref{tab:per-task-call}). DARL thus learns, from cost feedback alone, to trade additional staffing for fewer costly service failures under the task's asymmetric penalties.

\paragraph{Cloud allocation: lower congestion and total cost.}
Cloud allocation yields DARL's largest gains, with cost reductions of 44.7\% on Moirai~2.0 and 50.7\% on Chronos-2, versus 8.8\% and 18.6\% for SFT. The overload rate falls from 2.2\%
for Base on both backbones to 0.7\% on Moirai~2.0 and 0.5\% on
Chronos-2, and headroom breaches fall from 3.6\% to 1.1\% and 0.8\%,
respectively (Table~\ref{tab:per-task-catalog}). This is the setting where forecast accuracy and decision cost diverge most: as Figure~\ref{fig:motivation} illustrates, cost depends on which discrete capacity thresholds a forecast crosses, a structure that pinball loss ignores but decision-cost rewards capture directly.

\paragraph{Generator commitment: less balancing energy.}
DARL reduces generator cost by 3.1\% on Moirai~2.0 and 3.2\% on
Chronos-2, roughly eight times the 0.4\% reduction from SFT on each backbone. Since all demand must be served, much of this cost is unavoidable. Relative to
Base, DARL cuts balancing purchases by more than 70\%, from 2.47\% to 0.67\% of demand on
Moirai~2.0 and from 2.44\% to 0.62\% on Chronos-2, while surplus resale rises on both backbones
(Table~\ref{tab:per-task-gen}). DARL covers more of the realized demand through generation and advance purchases, reducing the energy bought at the higher balancing price.

\subsection{Ablation}
\label{sec:ablations}

\phantomsection
\paragraph{Exploration multiplier.}
\label{sec:ablation-kappa}

The exploration multiplier $\kappa$ scales the lower and upper QGE widths to $\kappa w_t^{-}$ and $\kappa w_t^{+}$, controlling the spread of training samples around the median forecast. Deployment always uses the median output ($\tau_D=0.5$), so $\kappa$ affects only training. We vary $\kappa\in\{0.25,0.5,1,2,4\}$ across all three tasks and both backbones, keeping other training settings and the learning-rate search fixed (Table~\ref{tab:ablation-kappa}).

The default $\kappa=1$, which uses the pretrained quantile gaps at their native scale and was fixed before this sweep, is best or within 0.3 points of the best in all six settings, so QGE needs no per-task tuning of the exploration scale. Smaller multipliers remain competitive, while large ones degrade performance, most sharply in cloud allocation, where $\kappa=4$ increases cost by about 3\% relative to Base on both backbones. Staffing also degrades at large $\kappa$, especially for Moirai~2.0, whereas generator commitment remains stable. Exploration calibrated by the pretrained model thus provides a robust default.

\phantomsection
\paragraph{Sampling policy.}
\label{sec:sampling-strategy}
The sampling policy is critical. QGE achieves lower decision cost than PL in all six settings and a mean reduction of 25.8\% versus 15.6\% (Table~\ref{tab:sampling-strategies}). Both configurations share the same GRPO update and hyperparameter tuning protocol and differ only in the forecast-sampling policy: QGE uses a two-piece normal kernel with frozen reference-derived widths, whereas PL interpolates trainable quantile outputs (Appendix~\ref{app:pl-details}). PL is competitive in staffing but gains less than QGE in cloud allocation, where it reduces cost by 24.0\% and 18.6\%, compared with 44.7\% and 50.7\% for QGE.

This gap likely reflects where each policy places its gradient. PL's within-segment log-density gradients mainly adjust adjacent quantile gaps, whereas QGE's location gradients directly move the median forecast used at deployment. This matters most in cloud allocation, where discrete capacity decisions and asymmetric congestion penalties make the deployed forecast especially consequential.

\begin{figure*}[t]
    \centering
    \includegraphics[width=\linewidth]{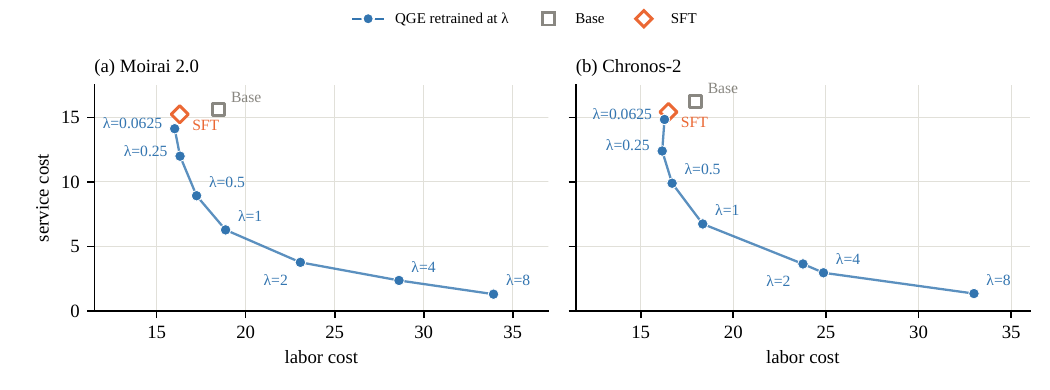}
    \caption{Cost preferences change the staffing trade-off. Each blue point is QGE retrained at a service weight $\lambda$; gray squares and orange diamonds show Base and SFT. Axes give unweighted, queue-normalized test costs, with lower values better. Labor cost measures staffing mismatch. Lines connect evaluated configurations.}
    \label{fig:pareto}
\end{figure*}

\subsection{Adapting to operational cost preferences}
\label{sec:properties}
\label{sec:pareto}

Because DARL optimizes whatever cost the reward encodes, changing the reward's weights changes the operational priority learned by the forecaster, with no change to the decision system. For staffing, we separate mismatch charges from service-failure penalties:
\begin{equation}\label{eq:cost-preference}
\ell_\lambda=\ell_{\mathrm{labor}}+\lambda\ell_{\mathrm{service}},
\qquad r_\lambda=-\ell_\lambda.
\end{equation}
Both components are normalized per queue. Labor cost measures under- and overstaffing mismatch under the task's charging rule; service cost includes breach and severity penalties (Appendix~\ref{app:staffing}). A larger $\lambda$ gives service failures more weight while retaining the staffing rule and its constraints. Each $\lambda$ requires a separate adaptation run; $\kappa$ independently controls the exploration scale.

Retraining at different service weights traces a controllable labor--service trade-off on both backbones (Figure~\ref{fig:pareto}). We use $\lambda\in\{0.0625,0.25,0.5,1,2,4,8\}$, with default $\lambda=1$, and plot unweighted cost components so that configurations trained under different preferences are directly comparable. Increasing $\lambda$ lowers service cost, generally at the price of higher staffing-mismatch cost. An operator can therefore express service priorities through the reward alone, which pinball-loss fine-tuning cannot offer.

\begin{table}[ht]
    \centering
    \small
    \setlength{\tabcolsep}{2.5pt}
    \caption{Exploration multiplier $\kappa$: test decision-cost change of the median forecast relative to the same backbone's Base (lower is better; bold: lowest cost per row).}
    \label{tab:ablation-kappa}
    \begin{tabular}{@{}lrrrrr@{}}
    \toprule
    & \multicolumn{5}{c}{$\kappa$} \\
    \cmidrule(l){2-6}
    & 0.25 & 0.5 & 1 & 2 & 4 \\
    \midrule
    \multicolumn{6}{@{}l}{\textit{Staffing}} \\
    \quad Moirai~2.0 & $-24.5\%$ & $\mathbf{-26.1\%}$ & $-26.2\%$ & $-22.6\%$ & $-2.3\%$ \\
    \quad Chronos-2  & $-25.0\%$ & $-25.4\%$ & $\mathbf{-26.6\%}$ & $-26.1\%$ & $-22.1\%$ \\
    \addlinespace
    \multicolumn{6}{@{}l}{\textit{Cloud}} \\
    \quad Moirai~2.0 & $-38.8\%$ & $-39.9\%$ & $\mathbf{-44.7\%}$ & $-36.7\%$ & $+2.9\%$ \\
    \quad Chronos-2 & $-48.8\%$ & $-46.6\%$ & $\mathbf{-50.7\%}$ & $-5.5\%$ & $+3.0\%$ \\
    \addlinespace
    \multicolumn{6}{@{}l}{\textit{Generator}} \\
    \quad Moirai~2.0 & $\mathbf{-3.1\%}$ & $-3.0\%$ & $\mathbf{-3.1\%}$ & $-2.8\%$ & $-2.0\%$ \\
    \quad Chronos-2  & $\mathbf{-3.2\%}$ & $\mathbf{-3.2\%}$ & $\mathbf{-3.2\%}$ & $-2.8\%$ & $-2.3\%$ \\
    \bottomrule
    \end{tabular}
\end{table}

\begin{table}[ht]
\centering
\small
\setlength{\tabcolsep}{2.5pt}
\caption{DARL configurations: test cost change relative to the same backbone's Base (lower is better; bold: lowest cost).}
\label{tab:sampling-strategies}
\begin{tabular*}{0.9\columnwidth}{@{\extracolsep{\fill}}lrr@{}}
\toprule
Backbone & DARL (PL) & \textbf{DARL (QGE)} \\
\midrule
\multicolumn{3}{@{}l}{\textit{Staffing}} \\
\quad Moirai~2.0 & $-23.4\%$ & $\mathbf{-26.2\%}$ \\
\quad Chronos-2 & $-23.4\%$ & $\mathbf{-26.6\%}$ \\
\addlinespace
\multicolumn{3}{@{}l}{\textit{Cloud}} \\
\quad Moirai~2.0 & $-24.0\%$ & $\mathbf{-44.7\%}$ \\
\quad Chronos-2 & $-18.6\%$ & $\mathbf{-50.7\%}$ \\
\addlinespace
\multicolumn{3}{@{}l}{\textit{Generator}} \\
\quad Moirai~2.0 & $-2.0\%$ & $\mathbf{-3.1\%}$ \\
\quad Chronos-2 & $-2.2\%$ & $\mathbf{-3.2\%}$ \\
\midrule
Avg. & $-15.6\%$ & $\mathbf{-25.8\%}$ \\
\bottomrule
\end{tabular*}
\end{table}

\subsection{Limitations}
\label{sec:limitations}

This work focuses on decision rules that consume a single forecast trajectory, with the median forecast as the default input. Other decision rules consume predictive distributions when evaluating candidate actions. For example, stochastic inventory control chooses order quantities by minimizing expected ordering, overstock, and stockout costs under a demand distribution. Stochastic generation scheduling minimizes expected shortage and excess-generation penalties under probabilistic load forecasts, subject to ramping constraints \citep{donti2017task}. These rules depend on demand uncertainty beyond a single median trajectory. Because DARL only requires cost queries, the same framework could in principle reward sampled predictive distributions rather than single paths; developing a suitable distribution-level policy is a natural direction for future work.

\section{Related Work}
\label{sec:related}

\paragraph{TSFM adaptation.}
Pretrained models such as Moirai~2.0 \citep{liu2025moirai2}, Chronos-2 \citep{ansari2025chronos2}, and TimesFM \citep{das2024decoder,timesfm3} forecast across domains without task-specific training. Full and parameter-efficient fine-tuning adapt their predictive behavior \citep{gupta2024beyond}, and recent work organizes a broader set of TSFM post-training strategies \citep{xie2026posttraining}. These methods primarily target predictive accuracy. DARL instead adapts quantile-output models for the operational cost of the decisions their forecasts induce, and makes the candidate-path policy explicit so that scalar decision-cost evaluations can guide adaptation.

\paragraph{Decision-focused learning.}
Training predictions for downstream decision quality is the goal of decision-focused learning \citep{donti2017task,wilder2019melding,mandi2024decision}. Differentiable optimization layers exploit convex structure \citep{amos2017optnet,agrawal2019differentiable}; SPO+ \citep{elmachtoub2022smart} and Fenchel--Young losses \citep{blondel2020learning} provide objectives for structured prediction and optimization. Blackbox-solver differentiation \citep{vlastelica2020differentiation} and perturbed optimizers \citep{berthet2020learning} support learning through combinatorial decisions. Learned losses provide another route, using locally optimized surrogates \citep{shah2022decision} or losses shared across instances \citep{shah2024leaving}.

Decision-focused forecasting has been studied in generator scheduling \citep{donti2017task} and dispatchable feeder optimization \citep{werling2023impact,beichter2024decision}. Most directly, \citet{beichter2025decision} combine parameter-efficient Moirai fine-tuning with a learned downstream-cost surrogate. DARL targets the same operational value but obtains its gradient by scoring sampled forecast paths against the existing decision system itself. Its update therefore needs only cost evaluations, without derivatives of the rule or a fitted cost surrogate whose approximation error would enter the training signal.

\paragraph{Forecasting RL.}
REINFORCE \citep{williams1992simple} and group-based policy-gradient methods \citep{shao2024deepseekmath,ahmadian2024back} provide general tools for reward-based post-training. TimeHF uses preference pairs from expert-designed forecasting models and unit-variance Gaussian scoring \citep{qi2025tpo}. TimeRFT rewards predictive quality \citep{li2026timerft}, while GTN-R regularizes probability mass near the realized future to address suboptimal collapse \citep{gtnr2026}. PostTime trains an LLM to revise TSFM forecasts with multimodal context \citep{liu2026posttime}. These approaches reward predictive quality or expert preferences. DARL instead rewards the operational decisions induced by candidate forecasts, and QGE constructs their path policy from trainable forecast outputs and frozen, input-dependent exploration scales rather than fixed-variance noise.

\section{Conclusion}
\label{sec:conclusion}

We introduced DARL, a framework that post-trains quantile-output time-series foundation models directly on the costs of the decisions their forecasts induce, using only cost queries to an existing decision system. Its QGE policy makes such models trainable with policy gradients by sampling around the trainable forecast with exploration scales from a frozen pretrained copy. Across staffing, cloud allocation, and generator commitment with Moirai~2.0 and Chronos-2, DARL outperformed predictive fine-tuning in all six settings, reducing decision cost by 25.8\% on average relative to the pretrained model, compared with 7.0\% for fine-tuning, and reward weights let operators steer the resulting trade-offs. These results suggest that when forecasts drive decisions, the decision system itself is a more informative training signal than forecast error.

\bibliography{references}
\bibliographystyle{icml2026}

\newpage
\appendix
\onecolumn
\section{Notation and framework interfaces}\label{app:notation}

Table~\ref{tab:notation} collects the notation, which separates the adaptation framework from its sampling policy, optimizer, and downstream decision. DARL is the decision-cost RL framework; QGE and PL are sampling policies within it, and GRPO specifies the parameter update. A sampled path $\hat{\bm y}$ is the RL action, while $a=D(\hat{\bm y},s)$ is the resulting operational commitment. Frozen reference widths are specific to QGE. Appendix~\ref{app:training-configurations} distinguishes the QGE and PL training configurations.
\begin{table}[htbp]
\centering
\small
\renewcommand{\arraystretch}{1.12}
\setlength{\tabcolsep}{5pt}
\caption{Core mathematical terms. ``Fixed'' refers to a training configuration or, for conditional widths, a fixed conditioning input.}
\label{tab:notation}
\begin{tabularx}{\textwidth}{@{}>{\raggedright\arraybackslash}p{2.5cm}>{\raggedright\arraybackslash}p{3.5cm}>{\raggedright\arraybackslash}X@{}}
\toprule
Symbol & Term & Definition and role \\
\midrule
$\bm x$, $s$, $\bm y$ & History, operational information, outcome & Observed time-series history, operational information available at planning, and the realized future used to evaluate candidate decisions. \\
$H$, $t$ & Horizon, coordinate & Forecast horizon and a forecast coordinate. \\
$\theta_0$, $\theta$ & Pretrained, trainable parameters & $\theta$ is initialized from the pretrained parameters and optimized. QGE retains a frozen copy $\theta_0$ for exploration widths. \\
$\bm q_{\theta_0,\tau}$, $\bm q_{\theta,\tau}$
& Reference and adapted output paths
& Forecast vectors at quantile level $\tau$ from the frozen reference and adapted models. \\
$q_{\theta_0,\tau,t}$, $q_{\theta,\tau,t}$
& Coordinate-wise quantile outputs
& Coordinate $t$ of the reference and adapted
output paths at quantile level $\tau$. \\
$\tau_D$ & Selected output index & Output used for the trainable location and deterministic deployment; default $0.5$. \\
$\bm f_\theta(\bm x)$
& Forecast used for decisions
& Deterministic forecast trajectory for decisions at deployment; for autoregressive generation, the rollout of conditional outputs at index $\tau_D$. \\
$f_{\theta,t}(\bm x)$
& Coordinate-wise forecast
& Coordinate $t$ of the forecast vector
$\bm f_\theta(\bm x)$.  \\
$\hat{\bm y}$ & Candidate forecast / RL action in training & Forecast path supplied to $D$; during RL training it is sampled from $\pi_\theta$ and evaluated through $D$ and $C$. \\
$D$, $a$ & Decision rule, operational decision & Fixed mapping $a=D(\hat{\bm y},s)$ and its resulting staffing, allocation, or generation-and-purchase plan. \\
$C$, $\ell$, $r$ & Cost model, loss, reward & $\ell(\hat{\bm y};s,\bm y)=C(D(\hat{\bm y},s),\bm y;s)$; reward $r=-\ell$. Costs are evaluated under the specified operational model. \\
$\mathcal S$, $\pi_{\theta,\mathcal S}$ & Sampling strategy, forecast policy & A completed path sampler, such as PL or QGE, and its training distribution. We suppress $\mathcal S$ in $\pi_\theta$ when the sampler is clear from context. \\
$Q_{\theta,t}$ & PL baseline interpolant & Interpolation of current quantile outputs for coordinate $t$ in \eqref{eq:pl-interpolant} (Appendix~\ref{app:pl-details}); a complete sampler also specifies ordering, tails, and path dependence. \\
$w^-_t$, $w^+_t$ & Conditional exploration widths & Positive lower and upper widths from $\theta_0$ by \eqref{eq:widths}. Fixed with respect to $\theta$ at a given conditioning input. \\
$\kappa$, $\epsilon_t$, $z_{0.9}$ & QGE exploration multiplier, floor, scale & Positive multiplier of both widths (default $\kappa=1$); positive reference-derived floor; standard normal 0.9-quantile used to scale reference gaps. \\
$K$ & Group size & Number of paths sampled per historical instance, with $K\ge2$. \\
$A_{ik}$ & Group-relative advantage & Negative cost of candidate $k$ standardized within window $i$ by \eqref{eq:grpo-advantage}. Written $A^{(k)}$ when the window index is suppressed. \\
$J_{\mathcal S}$, $J_\kappa$, $J$ & Training, QGE training, deployment objectives & Expected sampled cost for sampler $\mathcal S$; its QGE instance at fixed $\kappa$; cost of the deterministic forecast. \\
$\bm x_b$, $\hat{\bm y}_{<b}$ & Block input, sampled history & $\bm x_b=(\bm x,\hat{\bm y}_{<b})$ is the augmented input in autoregressive sampling; these histories are held fixed when evaluating conditional scores. \\
$\lambda$
& Service-cost weight
& Weight on service-failure penalties relative to labor costs in the staffing reward. \\
\bottomrule
\end{tabularx}
\end{table}

\section{Method details and analysis}
\label{app:method}

We specify the conditional QGE density and its autoregressive likelihood, then state the expected-cost score identity and show that QGE's continuous kernel avoids a boundary term that affects piecewise-linear policies.

\subsection{QGE density and reference widths}
\label{app:kernel}

\paragraph{Density and location gradient.}
QGE has a closed-form density normalized by the sum of its two widths. For one coordinate at fixed context $\bm x$, it is
\[
p_t(\hat y_t\mid\bm x)=\frac{\sqrt{2/\pi}}{\kappa(w^-_t+w^+_t)}
\exp\!\left[-\frac{(\hat y_t-f_{\theta,t}(\bm x))^2}{2\kappa^2w_t(\hat y_t;\bm x)^2}\right].
\]
Integrating the lower and upper pieces gives masses $w^-_t/(w^-_t+w^+_t)$ and $w^+_t/(w^-_t+w^+_t)$, respectively. The location is the mode and generally differs from the mean and median when the widths are asymmetric. Holding reference widths fixed gives the location score in \eqref{eq:score}. Thus the block policy is a location family at each conditioning input; the full autoregressive path policy is a product of such conditional densities.

Reference quantile gaps determine the kernel's scale without imposing quantile matching. Dividing by $z_{0.9}$ matches the usual normal conversion when the two gaps are equal and the floor is inactive. With unequal widths, the side probabilities change the cumulative mass at the mode, so the reference outputs need not be QGE's 0.1, 0.5, and 0.9 quantiles. The reference thus provides input-dependent, asymmetric exploration scales; QGE does not require them to be calibrated or decision-optimal, since the decision-cost reward determines where the forecast moves.

A positive floor keeps exploration nondegenerate when
reference quantile gaps vanish. The floor is
$\epsilon_t=\epsilon_0+\epsilon_1|q_{\theta_0,0.5,t}|$,
where $\epsilon_0>0$ and $\epsilon_1\ge0$ are fixed
absolute and relative floor coefficients, respectively.
The floor is held fixed at a given conditioning input.

\paragraph{Training and deterministic deployment.}
The stochastic training objective \eqref{eq:objective} and deterministic deployment target \eqref{eq:deployment-objective} evaluate different forecasts. For a fixed-input block and fixed parameters, QGE samples converge to the forecast location as $\kappa\to0$. Cost convergence additionally requires continuity at that location and an integrable dominating bound. At a decision boundary, sampled and deterministic costs need not agree even in this limit. For autoregressive rollout, continuity and domination must also control the conditional rollout. We therefore select checkpoints by deterministic validation cost, and Section~\ref{sec:ablation-kappa} shows empirically that the default $\kappa=1$ performs well across all settings.

\subsection{Autoregressive conditional likelihood}\label{app:autoregressive}

QGE extends directly to autoregressive backbones such as Moirai~2.0 by factoring the path density into conditional block densities and summing their scores. Partition a path into blocks $b=1,\ldots,B$ and define
$\bm x_b=(\bm x,\hat{\bm y}_{<b})$. At each block input, the trainable model supplies the
forecast location $\bm f_\theta(\bm x_b)$, while the frozen reference determines the exploration widths. Applying the coordinate-wise kernel within each block gives
\begin{equation}\label{eq:ar-policy}
\pi_\theta(\hat{\bm y}\mid\bm x)
=\prod_{b=1}^{B}p_{\theta,b}(\hat{\bm y}_b\mid\bm x_b),
\qquad
\nabla_\theta\log\pi_\theta
=\sum_{b=1}^{B}\nabla_\theta\log p_{\theta,b}(\hat{\bm y}_b\mid\bm x_b).
\end{equation}
Conditional score evaluation treats the sampled history $\hat{\bm y}_{<b}$ as a fixed input. Gradients flow through the forecast location $\bm f_\theta(\bm x_b)$ at that fixed input;they do not propagate through the random draws that produced earlier blocks. The widths are recomputed by the reference on the same sampled context and have no $\theta$ derivative in this score. Replacing $\bm x$ by $\bm x_b$ in the block score \eqref{eq:score} and substituting it into \eqref{eq:ar-policy} gives the path score used in \eqref{eq:estimator}.

Conditioning on sampled history still lets the policy change the distribution of later contexts and their associated widths. Thus each conditional kernel has frozen widths, while the full autoregressive path distribution need not be a single location family around a deterministic path.

\subsection{Expected-cost score identity}
\label{app:score-gradient}

For fixed $\kappa$, let $J_\kappa$ denote the QGE instance of
$J_{\mathcal S}$ in \eqref{eq:objective}. Suppose the path density
$\pi_\theta$ is positive and differentiable in $\theta$, the expected
absolute cost is finite, and the cost-weighted density derivative is
dominated in a neighborhood of $\theta$ by an integrable function over
forecasts and data. Differentiating under the integral gives the raw-cost identity
\begin{equation}\label{eq:expected-cost-score}
\nabla_\theta J_\kappa(\theta)
=\mathbb E\!\left[
\ell(\hat{\bm y};s,\bm y)
\nabla_\theta\log\pi_\theta(\hat{\bm y}\mid\bm x)
\right].
\end{equation}

\paragraph{Regularity of the QGE kernel.}
QGE's kernel is continuously differentiable at its moving location. At fixed conditioning input, the two-piece normal kernel has density proportional to
$\exp[-u^2/(2\kappa^2(w^-)^2)]$ for $u<0$ and
$\exp[-u^2/(2\kappa^2(w^+)^2)]$ for $u\ge0$.
The side probabilities in \eqref{eq:sampling} give matching density values at $u=0$. Both one-sided derivatives tend to zero there, so the kernel is continuously differentiable in its location. Its Gaussian tails control forecast-space integrals for polynomial-growth costs at fixed data and locally bounded model derivatives. The score identity additionally requires domination over the data distribution; a polynomial-growth loss alone does not establish every integrability condition.

\paragraph{Moving density boundaries.}
Consider a one-dimensional density $k(\hat y-f_\theta)$ with a join at
$\hat y=f_\theta$. The expected-cost integral splits into two pieces at
this join. As $f_\theta$ moves, the integration region on one side grows
and the region on the other side shrinks. If the cost is continuous at
the join, the net contribution from these moving limits is
\[
\ell(f_\theta)\,[k(0^-)-k(0^+)]\,\nabla_\theta f_\theta,
\]
where $k(0^-)$ and $k(0^+)$ are the left and right density limits.
The log-density score at a fixed sample describes changes within its
piece. The term above comes from movement of the join itself.

For PL, each segment's density depends on the gap between its predicted
quantiles. Adjacent segments can therefore have different density limits
at a shared knot, so moving that knot can contribute a boundary term to
the expected-cost gradient that the log-density score omits. For QGE, the density limits agree at the
join, so this term vanishes and the location score captures the full effect of moving the forecast. This is one motivation for QGE's continuous two-piece construction.




\section{Operational tasks and data}\label{app:tasks}

Each operational task instantiates the fixed interface $a=D(\hat{\bm y},s)$ and $C(a,\bm y;s)$ from Section~\ref{sec:problem}. Sections~\ref{app:staffing}--\ref{app:generator} specify the forecast quantities, committed decisions, and normalized realized costs, together with data processing and numerical settings. Each task combines public measured data with a standard decision model from the operations literature. Operational parameters and cost weights are fixed before training and identical for all compared methods; Table~\ref{tab:layer-sources} separates the measured inputs from the parameters set by us. We use $[z]_+=\max\{z,0\}$ throughout this appendix.

\begin{table}[htbp]
\centering
\footnotesize
\caption{Measured inputs, standard models, and parameters set by us.}
\label{tab:layer-sources}
\begin{tabular}{@{}p{1.6cm}p{3.6cm}p{4.6cm}p{3.4cm}@{}}
\toprule
Task & Measured & Standard model & Set by us \\
\midrule
Staffing & Calls and handle times per 15\,min (USBank) & Erlang-C staffing with a service-level target, occupancy cap and shrinkage \citep{gans2003telephone,aksin2007modern} & $\alpha$, $T$, $\sigma$, occupancy cap; penalties $\pi_{\mathrm b},\pi_{\mathrm s}$ \\
Cloud & CPU and memory usage, provisioned capacity (Bitbrains); instance prices (AWS, GCP) & Rental with an M/M/1 response-time penalty \citep{harchol2013performance} & $\beta$, $\rho^\star$, $\bar\rho$ \\
Generator & Hourly demand (GIFT-Eval Electricity) & Single-unit commitment with start-up and no-load costs and a minimum up-time \citep{carrion2006computationally}; day-ahead purchase with balancing settlement \citep{morales2014integrating} & Generator size $P$; minimum run time $L$; prices $c$ \\
\bottomrule
\end{tabular}
\end{table}

\subsection{Call-center staffing}\label{app:staffing}

The forecast $\hat y_t$ is the number of incoming calls in a 15-minute interval. The rule commits integer agent counts and evaluates staffing mismatch and missed service targets under realized calls and handle times.

\paragraph{Data.}
The USBank call center \citep{donin2006usbank} reports calls and average handle
time (AHT, in seconds; converted to minutes) per 15-minute interval for six queues (Retail, Business, Premier,
Telesales, Consumer Loans, Online Banking) from 26 March 2001 to 26 October
2003. All queues share one calendar split: training targets up to 15 June 2003,
validation 16 June--27 July 2003, test 28 July--26 October 2003. A window
belongs to the split of its target; its 4{,}000-step history may reach into
earlier splits. Missing history is kept as missing; missing targets are not
scored. 

\paragraph{Decision rule.}
The committed decision is $a=D(\hat{\bm y},s)=\hat{\bm N}$, where $\hat N_t$ is the scheduled agent count in interval $t$. For queue $q$, the rule uses forecast calls $\hat y_t$ and planning AHT $\bar\eta_q$, the training-period mean, to meet forecast service and occupancy constraints.
For a call-count input $z$, set $c(z)=\max\{1,\operatorname{trunc}(z)\}$.
Given an effective call count $c$ and AHT $\eta$ in minutes, the offered load is $\varrho=c\,\eta/15$ Erlangs, and
with $n>\varrho$ productive agents the Erlang-C service level, the fraction of
calls answered within $T$, is
\[
\mathrm{SL}(c,\eta,n)=1-P_{\mathrm{wait}}(\varrho,n)\,e^{-(n-\varrho)T/\eta},
\qquad T=20\,\mathrm{s}=\tfrac13\,\mathrm{min},
\]
where $P_{\mathrm{wait}}$ is the Erlang-C waiting probability. For
$n\le\varrho$ the queue is unstable and has no steady state, so we set
$\mathrm{SL}=0$; this never occurs in planning, which starts above $\varrho$,
only in the cost, when the realized load exceeds the productive staff. The planner
searches upward from $\operatorname{round}(\varrho+1)$ for the first count
$n_{\mathrm{SL}}$ meeting the target $\alpha=0.8$, enforces a maximum occupancy
of 0.85, and converts to scheduled positions under shrinkage $\sigma=0.3$:
\[
\mathcal E(c,\eta)=\Bigl\lceil\frac{\max\{n_{\mathrm{SL}},\lceil\varrho/0.85\rceil\}}{1-\sigma}\Bigr\rceil,
\qquad \hat N_t=\mathcal E\bigl(c(\hat y_t),\bar\eta_q\bigr).
\]

\paragraph{Cost.}
Staffing cost combines deviations from hindsight staffing with penalties for missed service targets.
With the realized calls $y_t$ and AHT $\eta_t$, the hindsight staffing is
$N_t^\star=\mathcal E(c(y_t),\eta_t)$ and the attained service level is
$\mathrm{SL}_t=\mathrm{SL}\bigl(c(y_t),\eta_t,\lfloor(1-\sigma)\hat N_t\rfloor\bigr)$.
Staffing deviations in agent-hours are $U_t=\frac14[N^\star_t-\hat N_t]_+$ and
$O_t=\frac14[\hat N_t-N^\star_t]_+$. Labor cost measures staffing mismatch relative to the hindsight schedule. It charges understaffing in every scored interval and overstaffing when the service target is met. Service cost combines a fixed breach charge and a severity charge when the service target is missed. The weight $\lambda$ sets the penalty for missed service targets
relative to labor cost. We use $\lambda=1$ in the default configuration. 
The resulting interval cost is
\[
\ell_{\lambda,t}
=
\underbrace{U_t+\mathbf{1}\{\mathrm{SL}_t\ge\alpha\}\,O_t}
_{\text{labor cost}}
+
\lambda\underbrace{
\mathbf{1}\{\mathrm{SL}_t<\alpha\}
\left[
\pi_{\mathrm b}
+\pi_{\mathrm s}
\left(\frac{\alpha-\mathrm{SL}_t}{\alpha}\right)^2
\right]}_{\text{service cost}},
\qquad \pi_{\mathrm b}=\pi_{\mathrm s}=2.
\]
The normalized cost of the committed schedule is
\[
\ell=C(\hat{\bm N},\bm y;s)=\Lambda_q^{-1}\sum_t\ell_t,
\]
where the sum is over scored intervals and the queue scale $\Lambda_q$ is its mean hindsight staffing in agent-hours per open training interval. This scale makes costs comparable across queues of different sizes. An interval is scored if its calls are observed and the queue
is open; a time-of-day slot is closed if it has zero calls on at least 90\% of
training days (Consumer Loans is open 07:45--20:15 and Online Banking is closed
00:30--06:15). Missing AHT is filled with the queue's training median over
intervals with calls.

The cost is a regret against the hindsight schedule, which has
zero cost. Overstaffing is charged in agent-hours, the unit of wage cost; a
wage bill alone would reward understaffing, so understaffing and service
failures are charged through $U_t$ and the penalty terms. Forecast-driven
staffing that trades staffing cost against service-level targets follows
\citet{gans2015parametric}.

\subsection{Cloud resource allocation}\label{app:cloud}

The forecasts $\hat y_t^{\mathrm{cpu}}$ and $\hat y_t^{\mathrm{mem}}$ are CPU usage in MHz and memory usage in KB at 5-minute intervals. The rule commits one catalog instance per hour and evaluates its rental price and congestion penalty under realized usage.

\paragraph{Data.}
The Bitbrains traces \citep{shen2015statistical} record the CPU (MHz) and
memory (KB) usage of 1{,}750 VMs every 5 minutes (the fastStorage and Rnd sets
of GIFT-Eval), together with each VM's provisioned cores, CPU capacity and
memory. Each VM's series is split in time: the first 22.5 days for training,
the next 2.5 for validation and the last 5 for testing. A window has a
4{,}000-step context and $H=48$ steps (4 hours); validation and test windows
start at the GIFT-Eval forecast origins, and training windows every 96 steps.
A window is used only if CPU and memory are both observed at at least 90\% of
its steps and of each hour's steps. This gives 37{,}569 training, 21{,}728
validation (1{,}589 VMs) and 28{,}137 test windows (1{,}591 VMs). Checkpoints
are selected on a fixed subset of at most 100 VMs per set with 2 windows each.

\paragraph{Decision rule.}
The committed decision is $a=D(\hat{\bm y},s)=(\hat\imath_j)_j$, where $\hat\imath_j$ is the catalog instance rented for hourly segment $j$. Its index determines CPU capacity, memory capacity, and hourly price. The planner minimizes price plus a forecast delay penalty using a fixed catalog of 27 types with the following fixed
on-demand price coefficients \citep{awspricing,gcppricing}: the GCP shared-core
types e2-micro (0.25 vCPU, 1\,GiB, \$0.0084/h), e2-small (0.5 vCPU, 2\,GiB,
\$0.0168/h) and e2-medium (1 vCPU, 4\,GiB, \$0.0335/h), and the AWS c5, m5 and
r5 families (2, 4 and 8\,GiB per vCPU at \$0.0425, \$0.048 and \$0.063 per
vCPU-hour; us-east-1, Linux) with 2, 4, 8, 16, 32, 48, 64 or 96 vCPUs. One vCPU
delivers the VM's provisioned MHz per core.

Renting instance $i$, with hourly price $p_i$, CPU capacity $C_i$ and memory
$M_i$, for hourly segment $\mathcal I_j$ under usage
$(y^{\mathrm{cpu}}_t,y^{\mathrm{mem}}_t)$ costs
\[
c_j(i;\bm y)=p_i+\beta\,p_{\mathrm{ref}}\,\Delta\sum_{t\in\mathcal I_j}
\bigl[e(y^{\mathrm{cpu}}_t/C_i)+e(y^{\mathrm{mem}}_t/M_i)\bigr],
\qquad
e(\rho)=\Bigl[\frac{1-\rho^\star}{1-\min(\rho,\bar\rho)}-1\Bigr]_+,
\]
with $\Delta=1/12$\,h per 5-minute step. Since $1/(1-\rho)$ is the mean
response time of an M/M/1 queue at utilization $\rho$ in units of the service
time \citep{harchol2013performance}, $e(\rho)$ is the relative delay above that
at the target utilization $\rho^\star=0.8$; the cap $\bar\rho=0.99$ bounds
$e(\rho)$ at 19 per resource (38 for CPU and memory combined). A step with excess delay $e$ costs
$\beta e$ times the reference instance's price for that step, with $\beta=1$.
The reference price $p_{\mathrm{ref}}$ is that of the cheapest catalog
instance covering the VM's provisioned cores and memory. For each segment the
planner rents $\hat\imath_j=\arg\min_i c_j(i;[\hat{\bm y}]_+)$, the cheapest
instance on the forecast. All rentals are fixed at the forecast origin, with no reforecasting.

\paragraph{Cost.}
Evaluation applies the rental-and-delay cost to actual usage: the rented instance is charged $c_j(\hat\imath_j;\bm y)$,
over steps where both CPU and memory are observed. The normalized window cost is
\[
\ell=C((\hat\imath_j)_j,\bm y;s)
=\frac{\sum_j c_j(\hat\imath_j;\bm y)}{p_{\mathrm{ref}}N_{\mathrm{seg}}},
\]
where $N_{\mathrm{seg}}$ is the number of hourly rentals. This expresses average hourly rent and delay cost in units of the reference instance's price. No hindsight
decision enters the cost: renting too little is charged through realized delay,
renting too much through price. Overload and headroom breach
(Table~\ref{tab:per-task-catalog}) count timestamps whose usage exceeds the
rented capacity or $\rho^\star$ of it.

\subsection{Generator commitment}\label{app:generator}

The forecast $\hat y_t$ is electricity demand in hour $t$. The rule commits a generator schedule and advance grid purchases over the whole horizon; realized cost includes generation and asymmetric shortage and surplus settlement.

\paragraph{Data.}
We use the hourly Electricity data of GIFT-Eval \citep{aksu2024gift}. A customer
is kept if its consumption from its first positive reading to the end of 2013
is complete, non-negative and at least 4{,}048 hours long, which leaves 342
customers. Training targets lie before 2014, validation targets in
January--June 2014 and test targets in July--December 2014. A window has a
4{,}000-hour context and $H=48$ hours. Training windows start every midnight;
validation and test windows tile their period without overlap. Windows whose
target contains a daylight-saving artifact are dropped, and artifacts in the
context are masked as missing. This gives 241{,}638 training, 30{,}438
validation and 31{,}122 test windows. Checkpoints are selected on 8 evenly
spaced validation windows per customer.

\paragraph{Decision rule.}
The committed decision is $a=D(\hat{\bm y},s)=(\bm u,\bm v)$, where $u_t\in\{0,1\}$ is the generator's off/on state and $v_t\ge0$ is the amount purchased from the grid in advance for hour $t$. Both are fixed before demand is observed.
Each customer's demand is measured, but no generator data exist for these
customers, so we assign each one generator of capacity $P$, the 0.9-quantile of
its training demand. Each window is an independent episode in which the
generator starts off. Commitment with start-up and no-load costs and a minimum up-time is
the single-unit form of unit commitment \citep{carrion2006computationally}, and
advance purchases settled at balancing and resale prices follow the
day-ahead/balancing structure of electricity markets \citep{morales2014integrating}.
There is no ramp limit, minimum down time, or storage.

The commitment objective balances generation, advance purchases, running, and start-up costs. Given the forecast $\tilde y_t=[\hat y_t]_+$ and start-ups $u^\uparrow_t=[u_t-u_{t-1}]_+$, the rule chooses
\[
\bm u\in\arg\min_{\bm u\in\mathcal U_L}\sum_{t}\bigl[c_{\mathrm g}\min(\tilde y_t,u_tP)+c_{\mathrm a}v_t(u_t)
+c_{\mathrm{on}}Pu_t+c_{\mathrm{st}}Pu^\uparrow_t\bigr],
\qquad v_t(u_t)=[\tilde y_t-u_tP]_+.
\]
Here $\mathcal U_L$ contains binary schedules with $u_0=0$ and at least $L=4$ consecutive on-hours after every start-up, all inside the horizon. The advance purchase $v_t$ covers forecast demand beyond committed generation. Dynamic programming solves this problem exactly.

\paragraph{Cost.}
Realized cost accounts for committed purchases and generator operation, then settles shortages and surplus.
Once demand $y_t$ is realized, only dispatch adapts: the generator produces
$g_t=\min([y_t-v_t]_+,u_tP)$, any remaining shortage
$\delta^+_t=[y_t-v_t-g_t]_+$ is bought at the balancing price, and any surplus
$\delta^-_t=[v_t+g_t-y_t]_+$ is resold. The realized cost, normalized by the
cost of buying $P$ for the whole episode, is
\[
\ell=C((\bm u,\bm v),\bm y;s)=\frac{1}{c_{\mathrm a}PH}\sum_{t}\bigl[c_{\mathrm a}v_t+c_{\mathrm g}g_t
+c_{\mathrm{on}}Pu_t+c_{\mathrm{st}}Pu^\uparrow_t
+c_{\mathrm b}\delta^+_t-c_{\mathrm e}\delta^-_t\bigr],
\]
with $c_{\mathrm a}=1$, $c_{\mathrm g}=0.6$, $c_{\mathrm{on}}=0.24$,
$c_{\mathrm{st}}=0.4$, $c_{\mathrm b}=4$ and $c_{\mathrm e}=0.5$. These are
representative values set by us, in units of the advance price: resale earns
less than generation costs, generation is cheaper than buying ahead, and
balancing is the most expensive source. Balancing supply is unlimited,
so all demand is served and balancing energy is not an outage rate.

\section{Experimental configurations and additional results}
\label{app:experiments}

We give the training configurations for all methods, the PL implementation, and per-task operational diagnostics. All methods use the same task-specific decision rule and cost evaluator.

\subsection{Training configurations}
\label{app:training-configurations}

Table~\ref{tab:training-configurations} summarizes the QGE and PL
training configurations. Both use the same GRPO update
\citep{shao2024deepseekmath}, with one on-policy step per rollout and
zero KL weight. For each historical instance, we draw $K=16$ forecast
paths and standardize their negative decision costs within the group
to obtain the advantages in \eqref{eq:grpo-advantage}. QGE samples
from a two-piece normal policy with frozen reference widths, and PL
samples from a piecewise-linear interpolation of the trainable
model's quantile outputs with exponential tails. For both
configurations, we select the checkpoint with the lowest validation
decision cost using median forecasts.

\begin{table}[ht]
\centering
\small
\caption{Training configurations for QGE and PL.}
\label{tab:training-configurations}
\begin{tabularx}{\textwidth}{@{}>{\raggedright\arraybackslash}p{3.3cm}>{\raggedright\arraybackslash}X>{\raggedright\arraybackslash}X@{}}
\toprule
Component & DARL (QGE) & DARL (PL) \\
\midrule
Policy & Two-piece normal at the median output; frozen reference widths; floor $\epsilon_0=0.01$, $\epsilon_1=10^{-3}$ & Piecewise-linear inverse CDF of the current quantiles with exponential tails (Appendix~\ref{app:pl-details}) \\
Group size & $K=16$ & $K=16$ \\
Advantage & Within-group standardized negative cost  & Within-group standardized negative cost \\
KL regularization & None & None \\
Entropy bonus & $0$ & $0$ \\
Exploration multiplier & $\kappa=1$ & Not applicable \\
Auxiliary pinball-loss weight & $0$ & $0$ \\
Deployment output index & $\tau_D=0.5$ & $\tau_D=0.5$ \\
Checkpoint criterion & Deterministic validation decision cost & Deterministic validation decision cost \\
\bottomrule
\end{tabularx}
\end{table}

\paragraph{Adaptation settings.}
All runs fine-tune all parameters of Chronos-2 and Moirai~2.0-R-small using AdamW ($\beta=(0.9,0.98)$, weight decay $0.1$, $\epsilon=10^{-6}$) with gradient-norm clipping at $1.0$. Training uses a fixed number of updates, a random seed of 42, and a single NVIDIA H200 GPU. SFT minimizes the multi-horizon pinball loss across all output quantiles using the same training windows. Chronos-2 predicts the entire forecast horizon in a single block, whereas Moirai~2.0 predicts up to 64 steps per block (four 16-step patches). Thus, $H=48$ requires one block, while $H=96$ requires two blocks of 64 and 32 steps. Checkpoints are saved at each validation step, and the checkpoint with the lowest validation cost based on median forecasts is selected. For each method, task, and backbone, we choose the learning rate by grid search over $\{10^{-6}, 3\times10^{-6}, 10^{-5}\}$, selecting the value whose best checkpoint has the lowest validation median-forecast cost. Table~\ref{tab:adaptation-settings} summarizes the task-specific settings and the chosen learning rate.

\begin{table}[ht]
\centering
\small
\caption{Task-specific adaptation settings (Chronos-2; Moirai~2.0 where they differ).}
\label{tab:adaptation-settings}
\begin{tabular}{@{}llll@{}}
\toprule
Setting & Staffing & Cloud & Generator \\
\midrule
Context / horizon $H$ & 4{,}000 / 96 & 4{,}000 / 48 & 4{,}000 / 48 \\
Training windows per update & 2 & 13 & 16 \\
Updates & 3{,}000 & 3{,}000 & 3{,}000 \\
Validation interval (updates) & 100 & 100 & 100 \\
Learning rate, SFT & $10^{-5}$; $10^{-6}$ & $10^{-5}$; $10^{-5}$ & $10^{-5}$; $10^{-5}$ \\
Learning rate, PL & $10^{-6}$; $3\times10^{-6}$ & $10^{-6}$; $10^{-5}$ & $10^{-6}$; $10^{-5}$ \\
Learning rate, QGE & $10^{-6}$; $10^{-5}$ & $3\times10^{-6}$; $10^{-5}$ & $10^{-6}$; $10^{-5}$ \\
\bottomrule
\end{tabular}

\smallskip
\end{table}

\subsection{PL baseline implementation}
\label{app:pl-details}

PL maps a sampled quantile level to a forecast by linearly interpolating the trainable quantile outputs. For $u\in[\tau_j,\tau_{j+1}]$, the interpolant at coordinate $t$ is
\begin{equation}\label{eq:pl-interpolant}
\begin{split}
Q_{\theta,t}(u;\bm x)
={}&q_{\theta,\tau_j,t}(\bm x)\\
&+\frac{u-\tau_j}{\tau_{j+1}-\tau_j}
\bigl(q_{\theta,\tau_{j+1},t}(\bm x)-q_{\theta,\tau_j,t}(\bm x)\bigr).
\end{split}
\end{equation}
For a uniform quantile-level draw on a strictly increasing segment, the resulting density is the quantile-level gap divided by the corresponding output gap.

In our implementation, PL uses all quantile outputs of each backbone, at levels $\tau_1<\cdots<\tau_M$: nine levels ($0.1,0.2,\ldots,0.9$) for Moirai~2.0 and 21 levels ($0.01,0.05,0.1,0.15,\ldots,0.9,0.95,0.99$) for Chronos-2. The predicted quantiles are sorted, and each adjacent gap is floored at $\delta_0+\delta_1(q_{\tau_M}-q_{\tau_1})$, where $\delta_0=0.01$ and $\delta_1=10^{-3}$; these PL constants are distinct from the QGE floor $\epsilon_t$. Gaps below this minimum are widened while keeping the lowest quantile fixed, with each adjustment shifting all higher quantiles upward by the added width. Outside $[\tau_1,\tau_M]$, the quantile function is extended with exponential tails. The tail scales are chosen to match the slopes of the adjacent interior segments, ensuring a smooth transition at the endpoints. The resulting density is constant within each interval between adjacent quantiles and decays exponentially beyond the extreme quantiles. Quantile levels are sampled independently across time steps and variables, conditional on the input. Sampling and replay use the same adjusted quantiles and probability density. The training score is thus the exact derivative of the log density within each segment, but excludes boundary terms arising from moving knots (Appendix~\ref{app:score-gradient}).

\subsection{Per-task operational outcomes}
\label{app:per-task}
\label{app:operational-analyses}
\label{app:diagnostics}

The diagnostic tables show how DARL's cost reductions arise from changes in the committed resources.
In staffing (Table~\ref{tab:per-task-call}), DARL (QGE) roughly halves service-target breaches and more than halves understaffed agent-hours relative to Base, at the price of more overstaffed hours, which the asymmetric penalties make worthwhile. Relative to PL, it has fewer missed-service intervals and overstaffed hours on both backbones, with slightly more understaffed hours; lower total cost reflects a better overall balance rather than uniform improvement on every metric.
In cloud allocation (Table~\ref{tab:per-task-catalog}), DARL (QGE) cuts overload and headroom-breach rates by roughly two-thirds or more relative to Base, far more than SFT or PL. In generator commitment (Table~\ref{tab:per-task-gen}), it buys far less balancing energy, resells more surplus, and starts the generator slightly less often. Balancing purchases are an energy-cost component, not an outage measure, because balancing supply is unlimited. Together, these diagnostics show that DARL learns task-specific commitment strategies that reflect each task's asymmetric penalties, which a predictive loss does not encode.

\begin{table}[!htbp]
\centering
\footnotesize
\setlength{\tabcolsep}{5pt}
\caption{Call-center staffing. Cost: change relative to Base; the Base row gives its absolute normalized cost. Diagnostics, for decisions: share of scored intervals missing the service level, and under- and overstaffed agent-hours per day.}
\label{tab:per-task-call}
\begin{tabular}{@{}lrrrr@{}}
\toprule
Method & Cost & Missed & Under (h) & Over (h) \\
\midrule

\multicolumn{5}{@{}l}{\textit{Moirai~2.0}} \\
Base & 34.06 (abs.) & 30.6\% & 87 & 62 \\
SFT & $-$7.4\% & 30.4\% & 71 & 56 \\
DARL (PL) & $-$23.4\% & 14.8\% & 34 & 111 \\
\addlinespace[2pt]
DARL (QGE) & $-$26.2\% & 14.6\% & 37 & 96\\
\addlinespace
\multicolumn{5}{@{}l}{\textit{Chronos-2}} \\
Base & 34.18 (abs.) & 31.6\% & 90 & 54 \\
SFT & $-$6.6\% & 30.1\% & 74 & 55 \\
DARL (PL) & $-$23.4\% & 17.0\% & 35 & 103 \\
\addlinespace[2pt]
DARL (QGE) & $-$26.6\% & 15.5\% & 36 & 93 \\
\bottomrule
\end{tabular}
\end{table}

\begin{table}[!htbp]
\centering
\footnotesize
\setlength{\tabcolsep}{5pt}
\caption{Cloud allocation. Cost: change relative to Base; the Base row gives its absolute cost. Diagnostics, for decisions: timestamps whose usage exceeds the rented capacity (overload) or 80\% of it (headroom breach).}
\label{tab:per-task-catalog}
\begin{tabular}{@{}lrrr@{}}
\toprule
Method & Cost & Overload & Headroom \\
\midrule

\multicolumn{4}{@{}l}{\textit{Moirai~2.0}} \\
Base & 0.815 (abs.) & 2.2\% & 3.6\% \\
SFT & $-$8.8\% & 1.9\% & 3.4\% \\
DARL (PL) & $-$24.0\% & 1.5\% & 2.8\% \\
\addlinespace[2pt]
DARL (QGE) & $-$44.7\% & 0.7\% & 1.1\% \\
\addlinespace
\multicolumn{4}{@{}l}{\textit{Chronos-2}} \\
Base & 0.830 (abs.) & 2.2\% & 3.6\% \\
SFT & $-$18.6\% & 1.6\% & 3.0\% \\
DARL (PL) & $-$18.6\% & 1.6\% & 3.0\% \\
\addlinespace[2pt]
DARL (QGE) & $-$50.7\% & 0.5\% & 0.8\% \\
\bottomrule
\end{tabular}
\end{table}

\begin{table}[!htbp]
\centering
\footnotesize
\setlength{\tabcolsep}{5pt}
\caption{Generator commitment. Cost: change relative to Base; the Base row gives its absolute cost. Diagnostics, for decisions: balancing purchases and resold surplus as a share of demand, and generator starts per day.}
\label{tab:per-task-gen}
\begin{tabular}{@{}lrrrr@{}}
\toprule
Method & Cost & Balancing & Resale & Starts/day \\
\midrule

\multicolumn{5}{@{}l}{\textit{Moirai~2.0}} \\
Base & 0.675 (abs.) & 2.47\% & 0.99\% & 0.68 \\
SFT & $-$0.4\% & 2.31\% & 1.12\% & 0.67 \\
DARL (PL) & $-$2.0\% & 1.35\% & 2.72\% & 0.63 \\
\addlinespace[2pt]
DARL (QGE) & $-$3.1\% & 0.67\% & 2.95\% & 0.63 \\
\addlinespace
\multicolumn{5}{@{}l}{\textit{Chronos-2}} \\
Base & 0.675 (abs.) & 2.44\% & 1.08\% & 0.66 \\
SFT & $-$0.4\% & 2.23\% & 1.29\% & 0.66 \\
DARL (PL) & $-$2.2\% & 1.36\% & 2.14\% & 0.64 \\
\addlinespace[2pt]
DARL (QGE) & $-$3.2\% & 0.62\% & 2.60\% & 0.63 \\
\bottomrule
\end{tabular}
\end{table}

\end{document}